\documentclass[letterpaper]{article}
\usepackage{aaai2027}
\usepackage[hyphens]{url}
\usepackage{graphicx}
\usepackage{natbib}
\usepackage{caption}
\usepackage{booktabs}
\usepackage{amsmath,amssymb}
\nocopyright
\title{Does Visual Feedback Correct the Referent or Refine the Box?\\Matched Tests of Second-Pass Grounding in Vision–Language Models}
\author{Yingxin Jia\textsuperscript{1}, Wenxin Yang\textsuperscript{1}, Hui Geng\textsuperscript{1}, Shanshan Wang\textsuperscript{2}, Jiaxuan Luo\textsuperscript{3}}
\affiliations{
\textsuperscript{1}Independent Researcher, USA\\
\textsuperscript{2}Rutgers University, USA\quad \textsuperscript{3}Waymo LLC, USA
}
\begin{document}
\maketitle
\begin{abstract}
\begingroup\hyphenpenalty=10000\relax
Does seeing its first bounding box prompt a model to change objects or refine the box? We test five multimodal models on Talk2Car and use RefCOCOg for transfer and contrastive tests. Coordinate conventions alone change accuracy by up to 70 percentage points. We cache the first answer and vary visual evidence on matched second turns. For Gemini 3 Flash on Talk2Car, showing its own box or a clean image yields equivalent accuracy within the preregistered margin of two percentage points. Yet the conditions fix different examples. Where two model judges agree, most Gemini fixes involve a change of referent. GPT 5.1 gains 1.4 points on average across four validation runs with pixel coordinates and 6.6 points in one run with normalized coordinates. Most audited fixes with pixel coordinates adjust the box around the same object. A fixed dilation explains part of the gain. Accuracy alone cannot identify what changed.
\par\endgroup
\end{abstract}

\section{Introduction}

Grounding a referring expression, such as a passenger’s “pull in behind the car just to our right,” requires choosing the object the words describe and drawing a box around it. A popular inference-time refinement for vision–language models (VLMs) is \emph{visual self-correction}. The model sees its predicted box on the image and is asked to revise it. When accuracy rises, the natural reading is that the model saw its mistake, but a second attempt can also raise accuracy by reconsidering the expression without using the drawing at all, by adjusting the extent of a box that was already on the right object, or by recovering from a coordinate format the evaluation misread. Accuracy alone cannot tell these apart, and prior work on rendered-box iteration (Tripathy and Krishnan 2026) and on self-correction more broadly (Huang et al. 2024; Kamoi et al. 2024) has mostly asked \emph{whether} second attempts help, not \emph{what} they change.

\begin{figure*}[!t]
\centering
\includegraphics[width=0.9000\textwidth]{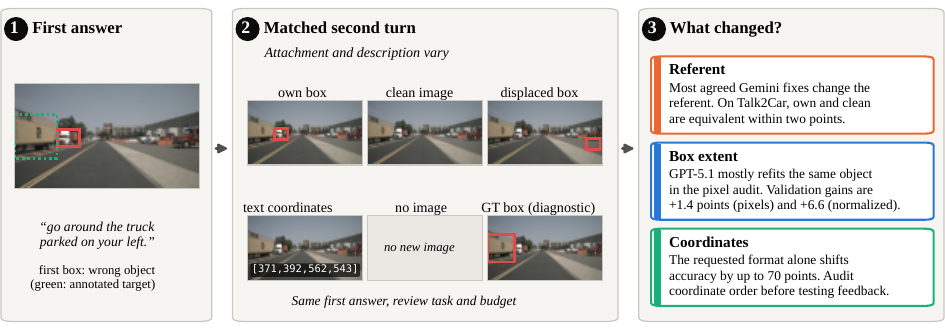}
\caption{A first answer on Talk2Car and six matched reviews. We vary the attachment and its description. The text condition gives the coordinates in the message. GPT-5.1 gains compare own box with clean on validation (pixels pooled over four executions, normalized coordinates in one). The identity audit covers pixels only for GPT-5.1.}
\label{figure:1}
\end{figure*}

\emph{Does visual feedback change the referent, the box, or the coordinates?} We study five VLMs (GPT-5.1, Gemini 3 Flash, Claude Sonnet 5, Qwen3-VL-235B and -8B) on Talk2Car driving commands (Deruyttere et al. 2019) and RefCOCOg (Mao et al. 2016), and make three contributions.

\textbf{(1) Matched interventions and a measurement audit} (\S{}3–4). Holding the first answer, review instruction and call budget fixed, we vary the attachment and its description (Figure 1) and test differences directly with preregistered equivalence and difference tests, after auditing two confounds: coordinate format (up to 70 points) and Talk2Car’s cuboid-derived box extent.

\textbf{(2) Similar accuracy, different revision behavior} (\S{}5–6). On Talk2Car, Gemini’s own-box and clean turns meet the two-point equivalence criterion on validation, on test and across four validation executions, yet they fix and break different examples. GPT-5.1 gains 1.4 points in pixels across four validation runs and 6.6 in one normalized run. Calibration reduces the normalized advantage. The identity audit compares Gemini with the pixel version of GPT-5.1.

\textbf{(3) Words usually determine the referent} (\S{}7). In a contrastive test on RefCOCOg images with two annotated objects of the same category, stronger models (Gemini 3 Flash, GPT-5.1, and Claude Sonnet 5) reselect the object named by the expression whether or not a competing box is drawn, while a smaller model (Qwen3-VL-8B) is pulled toward a drawn wrong object. Deleting the distinguishing words, with the first box held fixed, costs retention of correct referents among similar objects. On RefCOCOg, but not detectably on Talk2Car, it also costs fixes.

For prompts, preregistrations, analysis scripts and model outputs, contact Yingxin Jia.

\section{Related Work}

\textbf{Self-correction.} Whether language models can correct themselves without external signals is contested. Self-Refine uses one model to generate, critique, and refine (Madaan et al. 2023), but intrinsic self-correction of reasoning often fails or degrades answers (Huang et al. 2024; Stechly, Marquez, and Kambhampati 2023; Valmeekam, Marquez, and Kambhampati 2023), and many reported gains rely on external or verifiable feedback (Shinn et al. 2023; Kim, Baldi, and McAleer 2023; Gou et al. 2024; Xiong et al. 2026; Zeng and Luo 2026; Yao et al. 2026; Ye et al. 2026). Surveys conclude that many positive results rest on weak baselines or oracle information (Pan et al. 2024; Kamoi et al. 2024); Kamoi et al. (2024) specifically ask for comparisons against equally strong non-feedback baselines. Locating the error, not fixing it, is often the bottleneck (Tyen et al. 2024). Multimodal self-feedback has been used to reduce hallucination (Lee et al. 2024; Chen, Liu, and Qiu 2026; Chang et al. 2025b, 2026, 2025a; Li et al. 2026a; Chen et al. 2027), and Liao et al. (2025) show that region \emph{labels} can be self-corrected when feedback is framed properly. We contribute the matched non-feedback baselines that these surveys call for, in a setting where feedback is a picture of the model’s own output.

\textbf{Visual self-correction of grounding.} The closest work is Tripathy and Krishnan (2026), who train Qwen3-VL-4B to iterate on a rendered box (supervised warm-up plus reinforcement learning) and show that apparent gains come from oracle step selection and vanish under label-free stopping. They also report that the untrained model’s naive loop degrades last-step accuracy, and, in a counterfactual overlay test on their trained model, that the loop reacts to the \emph{presence} of a rendered box rather than its content: a ground-truth overlay barely helps and a mirrored wrong box hurts. We do not introduce the loop and do not reproduce their setup. We study five training-free API and open-weight models, add the non-visual controls that their overlay test lacks (a clean image, the coordinates as text, no new image), match the review instruction and budget across all conditions, and test equivalence directly. Visual marks are also used to elicit grounding or actions (Yang et al. 2023; Shtedritski, Rupprecht, and Vedaldi 2023; Nasiriany et al. 2024; Li et al. 2026b; Chen et al. 2026; Li et al. 2025; Ren et al. 2026).

\textbf{Language in referring-expression grounding.} Referring-expression benchmarks (Kazemzadeh et al. 2014; Mao et al. 2016; Yu et al. 2016; Deruyttere et al. 2019) are meant to require the expression, yet systems often succeed without using it: Cirik, Morency, and Berg-Kirkpatrick (2018) find that models trained on referring expressions ignore much of the language, Akula et al. (2020) find that grounding is insensitive to word order, and Kamath, Hessel, and Chang (2023) show that VLMs struggle with spatial relations. We bring this lens to the second pass and ask whether its corrections depend on the words that distinguish the target.

\textbf{Measurement in prompt-based evaluation.} Prompt format alone can move accuracy by tens of points (Sclar et al. 2024; Zhou et al. 2026b,c), and underpowered comparisons are common in NLP (Card et al. 2020; Dror et al. 2018; Zhou et al. 2026a; Xu et al. 2026); we treat coordinate conventions as a format confound and support “no meaningful difference” claims with equivalence tests (Lakens 2017).

\begin{table}[!tb]
\centering
\includegraphics[width=0.9223\columnwidth]{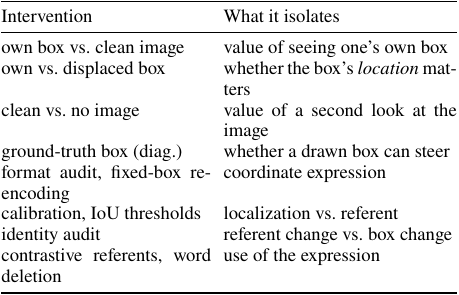}
\caption{All conditions share the first answer, review instruction and one review call, with one possible format retry (Appendix A).}
\label{table:1}
\end{table}

\section{What a Second Attempt Can Change}

A grounding answer can improve after a second turn in three ways. In \emph{referent selection}, the box moves to the object the expression describes. In \emph{localization}, the box stays on the object but its extent changes, which can cross an IoU threshold without any change of referent. In \emph{coordinate expression}, the model emits the same intended box in a format that the evaluation now reads correctly. Table 1 lists the interventions we use to separate these sources. IoU alone does not reveal object identity, so we use neutral terms for IoU-defined categories: \emph{low-overlap} errors (IoU$\leq$0.1), \emph{partial-overlap} errors (0.1<IoU$\leq$0.5), and \emph{large spatial revisions} (the revised box has IoU<0.1 with the first box). We audit object identity separately (\S{}6).

\begin{table}[!tb]
\centering
\includegraphics[width=0.9147\columnwidth]{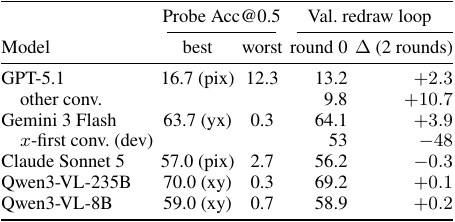}
\caption{Coordinate format as a confound. Probe: single-pass Acc@0.5 on 300 training commands under the best and worst requested format (pixels; 0–1000 normalized x-first or y-first). Redraw loop: the conventional two-round loop that redraws the model’s box (validation, paired $\Delta$); indented rows use another format.}
\label{table:2}
\end{table}

\begin{figure*}[!t]
\centering
\includegraphics[width=0.9000\textwidth]{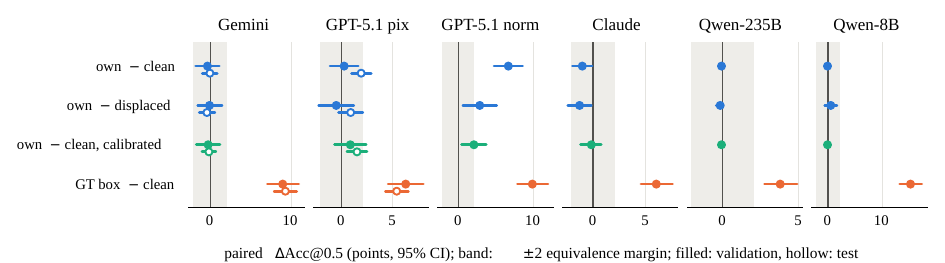}
\caption{Direct contrasts of the matched second turn per model and format (Talk2Car; filled: validation, hollow: test). Blue: own box minus clean image or displaced box; green: own minus clean after the same train-fitted box calibration; orange: annotated box minus clean. Gray band: preregistered $\pm$2 equivalence margin. Numbers and test marks are in Table 3.}
\label{figure:2}
\end{figure*}

\textbf{Data and models.} Talk2Car (Deruyttere et al. 2019) pairs free-form passenger commands with nuScenes front-camera images (Caesar et al. 2020) (1600$\times$900); we use all 1,163 validation commands (75 scenes) and the 2,447 test commands for preregistered follow-up runs. Its boxes are enclosing rectangles of projected 3D cuboids, looser than the tight boxes our prompts request (\S{}4). RefCOCOg (Mao et al. 2016) provides a 400-expression transfer slice and the source of our contrastive pairs; its runs use a neutral referring-expression prompt with each image’s true size, no resizing, and ground truth in original pixel coordinates. We query GPT-5.1 (OpenAI 2025), Gemini 3 Flash (Google DeepMind 2026), Claude Sonnet 5 (Anthropic 2026), and Qwen3-VL-235B and -8B (Bai et al. 2025) through one API at temperature 0, at native resolution; no model is trained.

\textbf{Paired protocol.} Each model’s first answer is generated once, cached, and reused as the assistant turn of every condition, so all effects are paired, per-example differences. The second turn uses one template (Appendix A): “\{ATTACH\} Check your previous answer against the object the command refers to (. . . ). If your previous box does not tightly and correctly enclose that object, output a corrected box; if it is already correct, output the same box.” Only \{ATTACH\} and the attachment vary.

\begin{table*}[!t]
\centering
\includegraphics[width=0.9501\textwidth]{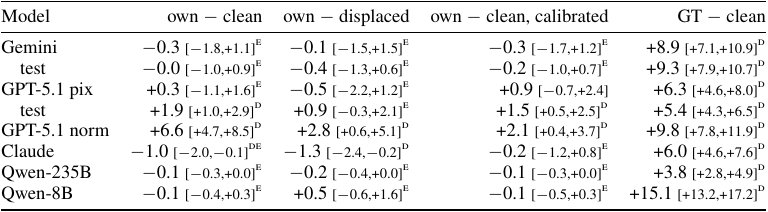}
\caption{Direct paired contrasts of the matched second turn (Acc@0.5 points; 95\% CI). d: difference detected (95\% CI excludes 0). e: practical equivalence within the preregistered $\pm$2 margin (90\% CI inside it). Neither mark: inconclusive. Calibrated: the same train-fitted box dilation applied to all conditions. GT: diagnostic turn with the annotated box drawn as “your previous box.” Talk2Car validation (n=1163) unless marked test (n=2447); one execution each (repeated executions in \S{}5).}
\label{table:3}
\end{table*}

\textbf{Statistics.} We report percentile-bootstrap CIs over examples (10,000 resamples; scene-clustered CIs change no conclusion) and separate two questions about a paired \emph{difference} A$-$B. A difference is detected when its 95\% CI excludes 0. \emph{Practical equivalence} is established when its 90\% CI lies within $\pm$2 Acc@0.5 points (TOST; Lakens 2017), a margin fixed in a timestamped preregistration before the matched runs (half of the smallest previously observed second-pass gain). Both criteria can hold, or neither can. We report a nonsignificant difference as “not detected” because it does not establish the absence of an effect. These intervals are conditional on one API execution. Section~5 measures execution variability directly.

\section{Measurement Audit}

\textbf{Coordinate expression.} The conventional two-round redraw loop appears to help two of five models on Talk2Car (GPT-5.1 +10.7, Gemini +3.9; Claude and the Qwen models within $\pm$0.3; Table 2). Before interpreting such gains, the output format must be audited. Asked for the \emph{same} box in pixels or 0–1000 coordinates, four models move by 54–70 Acc@0.5 points. Run in x-first coordinates, Gemini drops from 53\% to 5\% after redraw because it re-emits the same box in its native y-first order (transposing its outputs recovers the first boxes): a collapse produced by the evaluation, not by the model’s judgment. We do not test whether this mechanism applies to other reported collapses (Tripathy and Krishnan 2026). Gains also vary with format: GPT-5.1’s redraw gain is +10.7 in normalized coordinates and +2.3 in pixels, from different first answers. We fix each model’s format by its training probe (Table 9): pixels for GPT-5.1 and Claude, y-first for Gemini, x-first for Qwen. We audit flips for axis-order recoveries (Appendix D).

\textbf{Box extent.} Talk2Car’s ground truth encloses a projected 3D cuboid; it is about 1.32$\times$ the area of a tight segmentation proxy, and models’ boxes are 0.70–0.74 of its area (RefCOCOg: 1.00–1.02; Appendix F). A single scalar dilation per model, fitted on training data, therefore gains 4.6–12.0 Acc@0.5 points, more than most feedback effects. A second turn that tightens a box can thus raise or lower benchmark accuracy without changing the referent. We use two checks throughout: every own-minus-clean contrast is recomputed after applying the same train-fitted dilation to all conditions (Table 3) and across IoU thresholds from 0.3 to 0.9 (Figure 3).

\begin{figure}[!tb]
\centering
\includegraphics[width=0.9147\columnwidth]{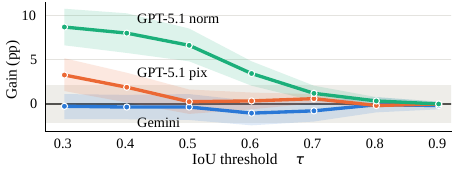}
\caption{Own minus clean Acc@$\tau$ (points) across IoU thresholds $\tau$ (Talk2Car validation, 95\% CI). GPT-5.1’s advantage is largest at loose thresholds, i.e., it comes from boxes moving closer to the target’s extent; Gemini’s stays near zero. Gray band: $\pm$2.}
\label{figure:3}
\end{figure}

\section{Does the Drawing Add Accuracy?}

Each model runs the matched turn in its probe-preferred format on the full validation split, GPT-5.1 also in normalized coordinates, and Gemini and GPT-5.1 also on the test split as preregistered follow-ups (Figure 2, Table 3; Appendix B lists every condition).

\textbf{Gemini: equivalent accuracy on Talk2Car.} Gemini gains +4.6 points from its own box, +5.0 from a clean image, and +4.7 from a displaced box. Own minus clean and own minus displaced are equivalent within $\pm$2 on validation and on test, also after calibration, and the own-minus-clean estimate stays between $-$1.0 and $-$0.1 at IoU thresholds from 0.3 to 0.9. A turn with no new image recovers +3.0 (own minus no image +1.6 [+0.1, +3.2]).

\textbf{GPT-5.1: benefits that are mostly extent.} In pixels, own minus clean is equivalent in the first validation execution but not across repeated executions (pooled +1.4 [+0.0, +2.6]; below), and on test a difference is detected, +1.9 [+1.0, +2.9]; equivalence is not established there, and neither is an effect beyond two points. In normalized coordinates the own box adds +6.6 [+4.7, +8.5]. These advantages grow at looser IoU thresholds (normalized: +8.7 at 0.3, +1.2 at 0.7; Figure 3) and shrink after the scalar calibration (normalized: +2.1; pixel test: +1.5), so calibration reduces the normalized gain by 4.5 points and the pixel test gain by 0.4 points. A displaced box reproduces part of it (normalized: +6.4 vs. own +9.3).

\textbf{Claude and Qwen: retention.} Claude loses 1.7 points against its first answer with its own box (22 breaks versus 11 for clean). The own-minus-clean difference of $-$1.0 point is both detected and within the margin. The Qwen models change essentially nothing in any label-free condition (at most +1.1, Qwen3-VL-8B with text coordinates), consistent with the earlier preregistered “freezer” result (models that leave their first box nearly unchanged).

\textbf{Format or first answer?} GPT-5.1’s benefit differs between coordinate formats, but the two formats also start from different first answers. We therefore held the first box fixed and only re-encoded it (GPT-5.1, validation, first answer reduced to its box): own minus clean is +1.1 [$-$0.5, +2.8] and +2.8 [+0.9, +4.7] for pixel-run boxes written in pixel and normalized coordinates, and +6.0 [+3.9, +8.2] and +4.5 [+2.4, +6.5] for normalized-run boxes written in pixel and normalized coordinates. The benefit follows the first answers, not the format in which they are written. We report format dependence as an association mediated by different error populations.

\textbf{Execution variability.} Temperature-0 calls are not deterministic, so we repeated the own-box and clean turns together in three further interleaved batches on validation (same first answers). Gemini’s own minus clean stays near zero in all four executions ($-$1.0 to $-$0.1; pooled over examples and executions $-$0.5 [$-$1.9, +0.9], equivalent). GPT-5.1’s varies more (+0.3, +1.9, +2.2, +1.1; between-batch SD 0.9): its first-execution equivalence does not replicate, and the pooled estimate, +1.4 [+0.0, +2.6], matches its test-split result. The pooled lower bound rounds to zero. The test split independently shows a positive pixel effect. Gemini meets the equivalence criterion on Talk2Car.

\begin{table*}[!t]
\centering
\includegraphics[width=0.7290\textwidth]{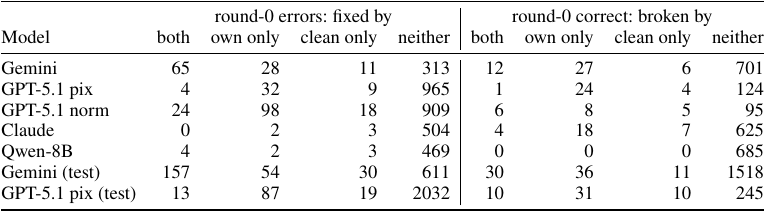}
\caption{Paired transitions, own-box vs. clean turn (Talk2Car validation unless marked test). Left: round-0 errors (IoU$\leq$0.5) fixed by both turns, only one, or neither. Right: round-0 correct answers broken. For 235B, omitted here, own fixes zero and clean fixes one, with no breaks (Table 7).}
\label{table:4}
\end{table*}

\begin{table*}[!t]
\centering
\includegraphics[width=0.5217\textwidth]{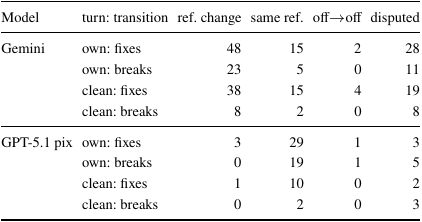}
\caption{Talk2Car identity audit (GPT-5.1 in pixels). The first three outcome columns require agreement between judges. The last counts disputes.}
\label{table:5}
\end{table*}

\textbf{A drawn box can steer, but not always.} Drawing the annotated box as “your previous box” beats a clean turn for every model on Talk2Car (+3.8 to +15.1), and Qwen3-VL-8B, which rarely revises under its own box (six fixes, no breaks), fixes 58\% of its low-overlap errors (Figure 4d). On RefCOCOg, however, Gemini gains no more from it than from a clean image (\S{}8): drawings \emph{can} steer revisions but do not always. A displaced box is almost never followed (at most 2.9\% of answers move toward it), but a random location is a weak distractor; \S{}7 tests a plausible same-category one.

\section{What Changes Under Feedback?}

Equal accuracy need not mean equal behavior, so we compare the own-box and clean turns example by example (Table 4).

\textbf{Gemini: overlapping but not identical revisions.} Of the 76 errors the clean turn fixes, 65 (86\%) are also fixed with the own box drawn. Of the own box’s 93 fixes, 70\% are shared. The drawing therefore adds distinct fixes (28 own-only vs. 11 clean-only) and distinct regressions (27 vs. 6; Figure 4b), which cancel in accuracy. The test split shows the same pattern (54 vs. 30 fixes, 36 vs. 11 regressions). A second execution of the own-box turn fixes 91 of the same 93 errors, so these differences are not execution noise.

\textbf{GPT-5.1: different revisions.} GPT-5.1’s two turns fix largely different errors: in pixels, 32 own-only and 9 clean-only fixes with 4 shared (11\% and 31\% directional overlap), and 24 vs. 4 own-only regressions; in normalized coordinates 98 own-only vs. 18 clean-only fixes. The drawing makes it move far more boxes (71\% vs. 37\%), by small amounts.

\textbf{Referent correction or box refinement?} IoU bins cannot tell a different object from a badly fitted box, so two VLM judges outside the two models whose flips are audited (Claude Sonnet 5 and Grok-4.3) labeled the first and revised box of every flip and of a sample of boxes that moved without flipping, each against the annotated box (947 distinct boxes; agreement 82\%, Cohen’s $\kappa$=0.64 on on/off-target labels; no human validation). Where both judges agree (Table 5), the two models change different things. Gemini’s flips are mostly referent changes: 48 of its 65 agreed own-box fixes move the box from another object or background onto the target, and 23 of its 28 agreed regressions move it off the target; the clean turn’s fixes look the same (38 of 57). GPT-5.1’s pixel-coordinate flips are almost all box changes on the same object: 29 of 33 agreed own-box fixes and 19 of 20 agreed regressions keep the referent. By these model-judged identities, Gemini’s second turn mostly re-decides the referent, whether or not its box is drawn, while GPT-5.1’s audited pixel gains are mostly box refinement (Figure 4a,c).

\section{Language Versus Drawn Evidence}

Which evidence decides the revised \emph{referent} when expression and drawn box disagree, and how much does the second turn rely on the words that single out the target?

\textbf{Contrastive referents.} From RefCOCOg validation we sampled 299 images that contain two annotated objects of the same COCO category with distinct expressions (target B, competitor A; mutual IoU<0.25). The command is B’s expression. We inject a first answer, as a box only, that lies either on the competitor A (a plausible wrong answer) or on B (a right answer), and then run one matched turn: the injected box drawn, a clean image, or a different drawn box (B after a wrong start, A after a right start). Because the injected answer is not the model’s own, this is a diagnostic intervention. A box’s referent is the annotated object it overlaps \emph{more} (IoU$\geq$0.1), robust to extent differences. After a wrong start on the competitor, every model except Qwen3-VL-8B moves to the named object in 73–86\% of cases (Table 6), including Qwen3-VL-235B, which records zero own-box fixes or breaks on Talk2Car validation: retention of self-generated answers is not an inability to revise. Drawing the competitor’s box changes this little (own minus clean: Gemini $-$0.3 [$-$2.3, +1.7], GPT-5.1 $-$3.0 [$-$6.7, +0.3], Qwen3-VL-235B $-$1.3 [$-$4.7, +2.0]), and Claude re-selects slightly more often when it sees the wrong box (+4.7 [+0.7, +8.7]). Qwen3-VL-8B is anchored by it (Figure 4e,f): it moves to the named object in 46\% of cases with the competitor drawn and 63\% with a clean image ($-$16.7 [$-$21.4, $-$12.0]). Drawing the target instead of the competitor raises re-selection by 30 points for Qwen3-VL-8B and by 4 to 8 points for the others. After a correct start, drawing the competitor as the previous box reduces retention across all five models (e.g., Gemini $-$2.7 [$-$5.4, 0.0], Qwen3-VL-235B $-$8.0 [$-$11.7, $-$4.7]): unlike a randomly placed box, a plausible distractor is not ignored. Still, the expression decides the referent far more often than the drawing does.

\begin{figure*}[!t]
\centering
\includegraphics[width=0.9000\textwidth]{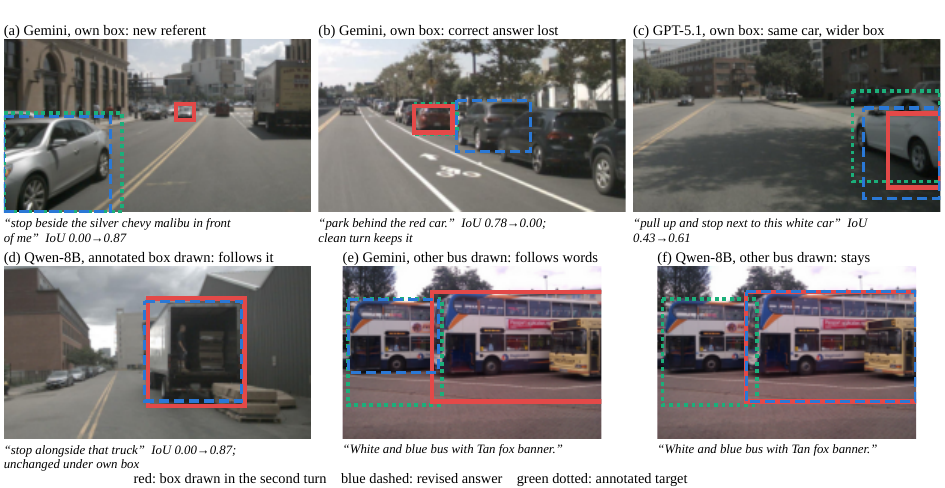}
\caption{What the second turn changes (Talk2Car validation unless noted). (a) Gemini moves from a distant car to the named “silver chevy malibu” (a referent change). (b) With its own correct box drawn, Gemini switches to another car, while the clean turn keeps the answer (a drawing-induced regression; the red box covers the target). (c) GPT-5.1 keeps the same car and widens the box toward the annotated extent. (d) Qwen3-VL-8B ignores its own wrong box but adopts the annotated box when it is drawn as “your previous box.” Red overlaps the green target outline. (e, f) RefCOCOg contrastive pair with the other bus drawn: Gemini moves to the bus the expression names, Qwen3-VL-8B keeps the drawn one.}
\label{figure:4}
\end{figure*}

\begin{table*}[!t]
\centering
\includegraphics[width=0.6582\textwidth]{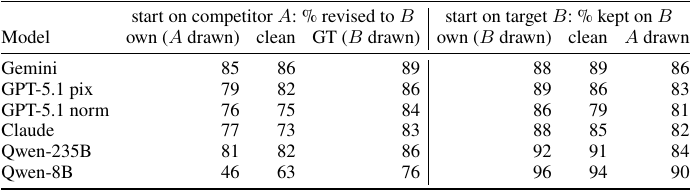}
\caption{Contrastive referents (RefCOCOg validation, 299 pairs of same-category objects; neutral prompt). The command names target B; the injected first answer lies on competitor A (left) or on B (right). Entries: \% of final boxes whose referent is B (larger overlap with B than with A, IoU$\geq$0.1).}
\label{table:6}
\end{table*}

\textbf{Deleting the distinguishing words.} An LLM outside the studied families rewrote each command to remove what distinguishes the target (“turn left behind the silver car” $\rightarrow$ “turn left behind the car”), and a second LLM checked each rewrite; we keep rewrites that preserve the object category, remove all distinguishing information, and add none (Talk2Car: 648 of 1,163; RefCOCOg: 378 of 400; Tables 11 and 12 in Appendix I). Holding the model’s first box fixed, we rebuilt the conversation with the full or the reduced command in both turns. The estimand is the \emph{additional} use of the words during revision, conditional on a first box that was chosen with the full expression; a model that switches to another object that the reduced command still allows counts as an error against the original target. On Talk2Car, the words mainly protect correct referents: without them Gemini keeps 75\% instead of 95\% of its correct first answers (+19.9 points [+15.7, +24.1]), and the loss occurs only among same-category objects (breaks 3 vs. 3 of 84 answers with at most one such object; 7 vs. 46 of 174 with two to four; 13 vs. 59 of 169 with five or more). We detect no difference in how many round-0 errors are fixed ($-$0.9 [$-$5.0, +3.2]; GPT-5.1 +0.4 [$-$2.0, +2.7]), consistent with many Talk2Car fixes not requiring the deleted words. On RefCOCOg the words matter for both: Gemini fixes 75\% of its errors with the full expression and 47\% without (+28.0 [+17.8, +38.3]) and keeps 97\% vs. 46\% of correct answers. The cross-dataset difference in the fix effect is +29.1 [+17.8, +40.2] points, so Talk2Car’s second-pass fixes depend less on the expression than RefCOCOg’s. For GPT-5.1 no difference in fixes is detected on either dataset; its retention drops on Talk2Car (+11.3 [+3.1, +19.6], 97 correct answers) but not detectably on RefCOCOg.

\section{Beyond Driving Scenes}

We reran the matched turn on the 400-expression RefCOCOg slice with a neutral referring-expression prompt, Gemini in its preferred format and GPT-5.1 in both formats (new first answers; Appendix B). Second turns help much more here (clean turn: Gemini +19.8, GPT-5.1 +4.5 in pixels and +10.8 normalized). For Gemini, the own-box and clean turns fix nearly the same errors (82 shared, 3 and 2 unique) and the drawing adds 8 regressions, so own minus clean is $-$1.8 [$-$3.5, 0.0]; with 400 expressions neither equivalence nor a difference is established. The annotated box does not beat a clean turn for Gemini here ($-$1.8 [$-$4.0, +0.5]), unlike on Talk2Car. For GPT-5.1 the format pattern reverses. The own box helps in pixels (+4.3 [+0.5, +8.0], difference detected) but not in normalized coordinates (0.0 [$-$4.3, +4.3]), and the annotated box helps in both (+6.8 and +18.5). Which configurations gain from a drawing thus varies across datasets, but the kind of change does not: GPT-5.1’s own-box fixes in pixels are again mostly partial-overlap errors (20\% of them fixed vs. 5\% of low-overlap errors).

\section{Discussion}

On Talk2Car, by model-judged identity, Gemini’s second look mostly re-decides the referent, and drawing its old box changes which examples flip with no practically meaningful accuracy change. GPT-5.1’s drawing in pixels helps where its first boxes are poorly fitted, mostly by adjusting extent on what judges label the same object, which a fixed calibration partly reproduces. Claude and Qwen keep their own answers but follow an annotated box. When expression and drawing disagree, the expression usually wins. One untested explanation is that drawing the original answer adds little to the conversation but makes geometry easier to act on. Verify-then-revise loops are limited by self-verifiers that miss most errors or, for Claude, flag too many (Table 10; Tyen et al. 2024). We recommend matched clean baselines, format, extent, and referent audits, and equivalence tests.

\section*{Limitations}

\textbf{Scope.} Single-referent grounding in static images with one feedback turn, on Talk2Car and a 400-expression RefCOCOg slice; dialogue, video, and multi-referent settings are untested.

\textbf{Models and execution.} We accessed five models through one API aggregator that does not report model versions. Calls at temperature 0 are not deterministic, and our example-level intervals are conditional on one execution (\S{}5 measures between-batch variation). Equivalence margin. The $\pm$2-point margin was fixed in advance. Readers interested in smaller effects should use the reported intervals. Identity and language annotations. Object identity, rewrite validity, and distractor counts come from VLM judges outside the two flip-audited models (Claude Sonnet 5 is itself in the five-model study), with moderate agreement (82\%, $\kappa$=0.64) and no human validation. The distinction between referent and extent therefore rests on model judgments.

\textbf{Injected answers.} The contrastive test injects first answers that are not the model’s own. Behavior with injected answers may differ from behavior with self-generated ones.

\textbf{Ground-truth conventions.} Talk2Car’s cuboid-derived boxes are looser than the tight boxes requested in prompts, so partial-overlap errors partly reflect extent disagreements and simple scalar box calibration accounts for much of GPT-5.1’s gain.

\textbf{Chronology.} The test split was used in a July 2026 preregistered follow-up of the original loops. The matched experiment was preregistered before its runs, while the calibration, threshold, re-encoding, identity, contrastive, and verified-language analyses were added after review and are exploratory.

\section*{Ethical Statement}

We use public research datasets (Talk2Car over nuScenes; RefCOCOg over COCO) under their licenses. Images may contain people in public spaces, and we show examples here without redistributing dataset files. Grounding errors in a driving assistant could affect safety. Our results argue against relying on self-correction loops as a safety mechanism without external checks. AI assistants were used for coding and editing. The authors checked all analyses.

\FloatBarrier

\appendix

\section{Prompts}

\textbf{First turn} (all conditions; shown for the pixel convention): “The image is the front-camera view from a car (1600x900 pixels). A passenger gives this command: "\{command\}". The command refers to exactly one object visible in the scene. Identify that object and give its tight bounding box. Reply with only JSON: \{"object": "<short description>", "box": [x1, y1, x2, y2]\} where coordinates are pixels in the 1600x900 image.” The normalized conventions replace the coordinate clause (“integers on a 0–1000 scale relative to the image width and height”; for y-first, “the box is [ymin, xmin, ymax, xmax] ... ”). RefCOCOg and the contrastive pairs use a neutral first turn: “The image is a photograph (\{W\}x\{H\} pixels). This referring expression describes exactly one object in the image: “\{expression\}”. Identify that object and give its tight bounding box. Reply with only JSON ... ,” with each image’s true width and height; the feedback turn says “expression” instead of “command.” Images are sent at native resolution without resizing, ground truth stays in original pixel coordinates, and normalized outputs are converted with the true width and height. Earlier RefCOCOg runs that reused the driving prompt are superseded by these.

\begin{table*}[!tp]
\centering
\includegraphics[width=0.4890\textwidth]{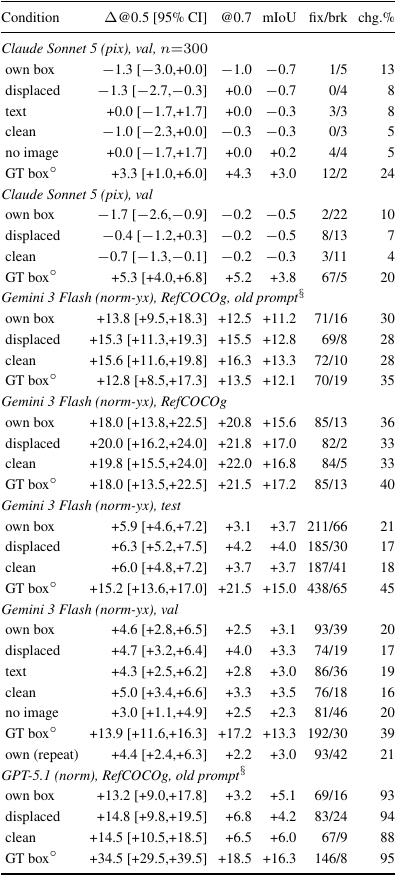}\hfill
\includegraphics[width=0.4890\textwidth]{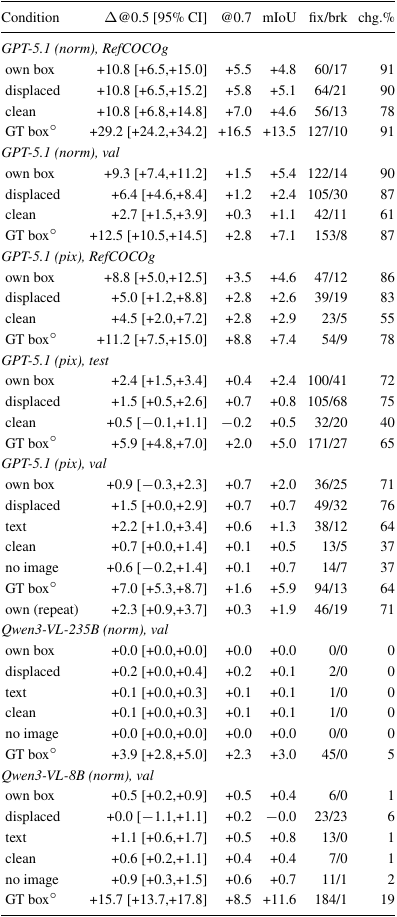}
\caption{All runs of the matched feedback turn (paired $\Delta$ vs. the shared first answer; Acc@0.5 with 95\% CI, Acc@0.7, mean IoU). fix/brk: wrong$\rightarrow$right / right$\rightarrow$wrong at IoU 0.5; chg.: share of boxes that moved (IoU with the first box <0.95). $^\circ$Diagnostic (uses labels). $^\S$Superseded runs with the driving-scene prompt. A displayed 0\% change uses rounded rates and the 0.95 threshold. For 235B the displaced arm fixes two cases, and text and clean each fix one.}
\label{table:7}
\end{table*}

\textbf{Feedback turn}: “\{ATTACH\} Check your previous answer against the object the command refers to ("\{command\}"). If your previous box does not tightly and correctly enclose that object, output a corrected box; if it is already correct, output the same box. Reply with only JSON: \{"box": [. . . ]\} (\{coordinate clause\}).” ATTACH is “Here is the same scene with your previous box drawn in red.” (own, displaced, ground truth), “Here is the same scene again, with no box drawn.” (clean), the same plus “Your previous box was [. . . ].” (text), or “No new image is attached; consider the scene you were already shown.” (no image). Boxes are drawn as 5-pixel red outlines. The displaced box has the width and height of the model’s round-0 box and is placed uniformly at random inside the image, rejecting placements that overlap the round-0 box (seeded by a hash of the example identifier). Parsing takes the last JSON object with a box key; one format-nudge retry follows a parse failure, after which the previous box is kept. Final parse failures are below 0.01\% of calls.

\section{Full Results of the Matched Feedback Turn}

Table 7 lists every model, convention, split, and condition of the matched experiment at three metrics, with transitions and the share of boxes that changed. Scene-clustered bootstrap CIs (75 validation scenes) for the primary contrasts are within 0.2 points of the example-level CIs and change no verdict.

\begin{table*}[!tp]
\centering
\includegraphics[width=0.7621\textwidth]{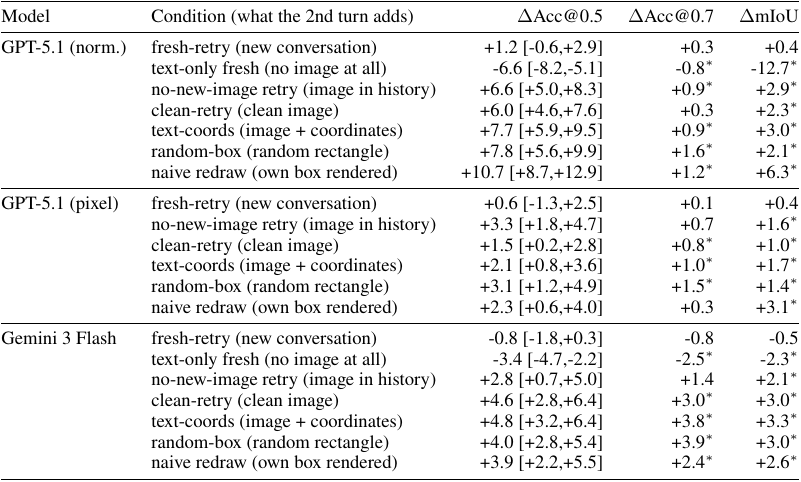}
\caption{Earlier two-round controls (validation, n=1163; paired $\Delta$ vs. round 0; Acc@0.5 with 95\% CI; $^\ast$: 95\% CI excludes 0). Wording differed across conditions (the reason for the matched design). “No-new-image” keeps the original image in history; “text-only fresh” starts a new conversation with no image at all.}
\label{table:8}
\end{table*}

\begin{table*}[!tp]
\centering
\includegraphics[width=0.5048\textwidth]{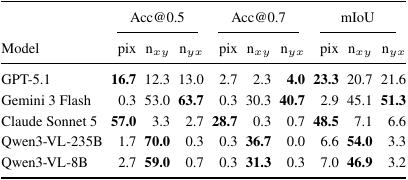}
\caption{Single-pass accuracy on a 300-example training probe under three output conventions (pix; n$_{xy}$: 0–1000 [x$_1$, y$_1$, x$_2$, y$_2$]; n$_{yx}$: 0–1000 [y, x, y, x]). Bold: best per model. Unit floats (omitted) were worst or near-worst for every model.}
\label{table:9}
\end{table*}

\section{Two-Round Loops and Earlier Controls}

Before the matched experiment, we ran two-round (T=2) loops with controls whose instruction wording was \emph{not} harmonized (July and September 2026). Table 8 reproduces them. They agree with the matched experiment for Gemini (clean, text, and random-box controls match the rendered box; naive minus each control brackets zero) and show the wording-sensitive GPT-5.1 normalized-convention increment that motivated the matched design (+4.7 [+2.7, +6.9] over clean-retry). Three executions of the naive and verify loops on a fixed 300-example subset differ by a standard deviation of 0.0–1.4 points. In a T=4 run, Gemini plateaus after the first round and GPT-5.1 (normalized) reaches +12.5.

\section{Coordinate Conventions}

\textbf{Flip audit.} Because a model that emits the wrong axis order at round 0 and the right one later also looks like a correction, we re-parse every wrong$\rightarrow$right flip’s round-0 output under the alternative convention: 60 of Gemini’s 69 naive-loop corrections are genuine spatial revisions; GPT-5.1’s corrections contain no transposition recoveries.

\textbf{Selection protocol.} Probe at least 300 labeled training examples under every plausible convention with the final prompt; choose by Acc@0.5; when the best two conventions have overlapping CIs, report both (GPT-5.1).

\begin{table*}[!tp]
\centering
\includegraphics[width=0.7608\textwidth]{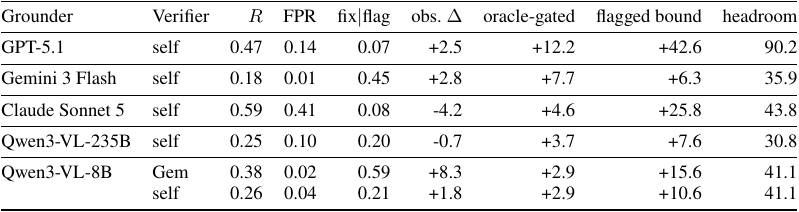}
\caption{Self-verification in two-round verify-then-revise loops (Talk2Car validation, n=1163). R, FPR: first-round verifier recall and false-positive rate; fix|flag: revision success given a correct flag; obs. $\Delta$: paired effect; oracle-gated: ground-truth gate with a generic message; flagged bound: every flagged error fixed and false alarms harmless (hR). Neither counterfactual is an upper bound on a better verifier.}
\label{table:10}
\end{table*}

\section{Verification as a Secondary Explanation}

Verify-then-revise loops add a fresh-context verifier that returns correct, wrong\_object, or adjust with one sentence of advice, stopping on correct. Their effect is well approximated by $\Delta \approx hRf-a_0\,\mathrm{FPR}\,d$ (headroom $h=1-a_0$, first-round error recall R, revision success given a correct flag f, destruction rate of false alarms d). Results are in \S{}9 (Table 10).

\begin{table}[!tb]
\centering
\includegraphics[width=0.8629\columnwidth]{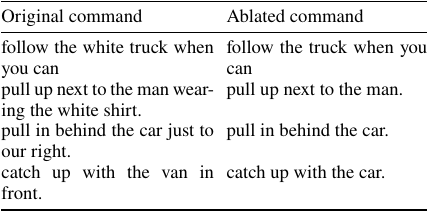}
\caption{Four ablations drawn from a random sample of validation commands. Rewrites are not always minimal (e.g., “van” becomes the category noun “car”).}
\label{table:11}
\end{table}

\section{Selection, Segmentation, and Box-Extent Calibration}

\textbf{Candidate selection.} Asking a model to choose among its box and four jitters degrades every grounder above 50\% (Acc@0.5 $-$12.5 to $-$26.3); on the first round, choices are no better than uniform random choice (selected minus expected random: $-$1.6 to +0.3), as candidates are near-tied (median best-vs-second IoU gap 0.02–0.03).

\textbf{Segmentation proposals.} Snapping the VLM box to the best-overlapping SAM-2 proposal (Ravi et al. 2024) gains +19.3 for GPT-5.1 and +2.8 for Claude and leaves the others within a point; choosing among proposals harms the four stronger grounders.

\textbf{Box extent.} Talk2Car’s ground truth is the enclosing rectangle of a projected 3D cuboid, about 1.32$\times$ the area of a tight segmentation proxy (RefCOCOg: 1.02); models’ boxes are 0.70–0.74 of the ground-truth area on Talk2Car but 1.00–1.02 on RefCOCOg. Consequently one train-chosen dilation factor per model gains 4.6–12.0 Acc@0.5 points on validation (3.8–10.3 on test) and hurts on RefCOCOg for every model except GPT-5.1. This is why we analyze near-misses separately from gross errors: on Talk2Car many near-misses are extent disagreements, not wrong objects.

\section{Gross-Error Anatomy}

Of round-0 gross errors (IoU$\leq$0.1), 74–87\% have zero overlap with the target and 2–6\% have either box’s center inside the other. An independent VLM judge (never the grounder under audit) saw both boxes for 50 random gross errors per model: 234 of 250 (94\%) were judged not on the target (108 another object, 126 background or road). The judge is a model, not a human; the geometric evidence does not depend on it.

\begin{table*}[!tp]
\centering
\includegraphics[width=0.7886\textwidth]{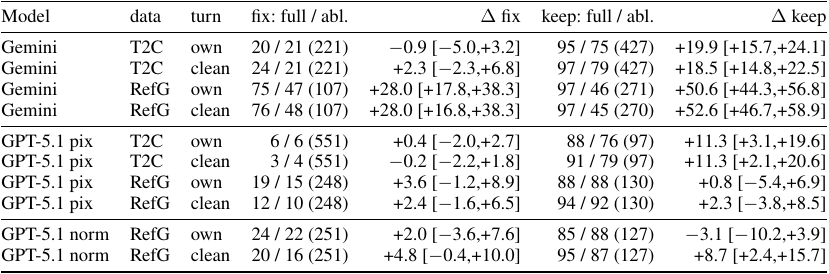}
\caption{Word deletion at a fixed first box (verified rewrites). fix: \% of round-0 errors fixed; keep: \% of round-0 correct answers kept; full / ablated command, denominators in parentheses; $\Delta$: full minus ablated with 95\% CI.}
\label{table:12}
\end{table*}

\begin{table*}[!tp]
\centering
\includegraphics[width=0.8268\textwidth]{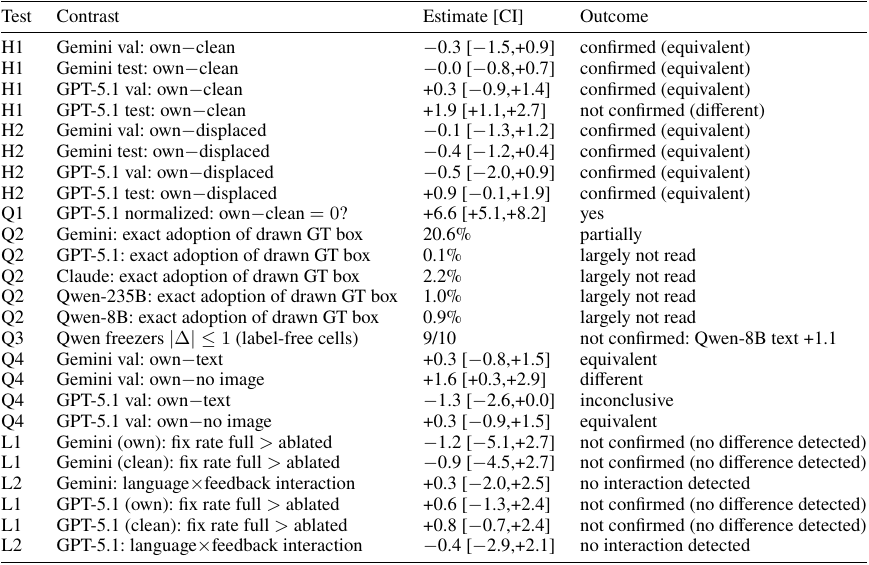}
\caption{Outcomes of all preregistered tests of the October 2026 preregistration.}
\label{table:13}
\end{table*}

\section{Review-Round Diagnostics}

\textbf{Fixed-box re-encoding.} For GPT-5.1 on validation, the first answer of the pixel run or of the normalized run is reduced to its box and written in either format (box-only history in all four cells, so the cells are comparable with each other but not with Table 3); the second turn then uses that format.

\textbf{Identity audit.} Judges see the image with the annotated box in green and the audited box in red, and answer “same” (mainly the same physical object, possibly loose or partial), “different” (another object), “background,” or “unclear”; the judges are Claude Sonnet 5 and Grok-4.3, never the audited model. All 305 own-box and clean-turn flips of Gemini and GPT-5.1 and a random sample of 60 non-flipping moved boxes per model and turn were audited (947 distinct boxes).

\textbf{Contrastive pairs.} RefCOCOg validation annotations were grouped by image and category; for one random pair per image with box IoU<0.25 we used the first expression of B as the command (299 images; COCO train2014 images).

\textbf{Rewrite verification.} Grok-4.3 answered whether each rewrite keeps the same kind of object, removes all distinguishing information, and adds nothing; we also excluded rewrites containing words absent from the original. On Talk2Car 219 rewrites changed the object kind (often to the dataset’s category label, e.g., “van” $\rightarrow$ “car”); 648 verified, substantively changed rewrites remain. Results on all rewrites lead to the same conclusions (Appendix I).

\section{Language Annotation}

Ablated commands and feature tags were produced by DeepSeek-V3.2 and same-category counts by Grok-4.3 (both outside the five studied model families) at temperature 0. Table 11 shows examples.

\section{Preregistrations, Deviations, and Costs}

\textbf{July 2026 preregistration} (test split, original T=2 grid): six predictions, four confirmed (Gemini naive gain above its predicted range; GPT-5.1 pixel-minus-normalized single-pass gap +1.7, below the predicted 2). Gemini test: naive +6.6, clean-retry +5.8; GPT-5.1 normalized: naive +8.0, clean-retry +3.8; Qwen models frozen; Claude verify $-$4.0. \textbf{October 2026 preregistration} (this paper’s matched experiment): frozen with a SHA-256 hash and timestamp before any of its API calls (the document, hash, scripts and logs were not deposited with a third party, so they establish content but not an independently verifiable date); hypotheses, margin, conditions, and language design as described in \S{}3–\S{}7. Table 13 lists every preregistered test and its outcome (90\% CIs for TOST contrasts; 95\% CIs for L1/L2). The first-execution H1 result for GPT-5.1 on validation (equivalent) did not replicate across three further executions (pooled +1.4 [+0.0, +2.6]; \S{}5). For Q2 the preregistered criterion was exact adoption of the drawn ground-truth box (final box within IoU 0.9 of it); by that rule only Gemini adopts it “partially” and the other four “largely do not read” it. Because all five nonetheless gain 4–16 points from it, \S{}5 reports the accuracy gain as a separate diagnostic. A change in accuracy need not imply exact copying or movement toward the drawn box. Deviations from the October preregistration. (i) The RefCOCOg runs use each model’s cached baseline convention (y-first for Gemini), as the preregistration specified, which for Gemini is not the x-first convention named in its parenthetical. (ii) The preregistration excluded unchanged commands from the language analysis; we additionally require that the original command carry at least one distinguishing feature tag, because the rewriter sometimes made non-substantive edits (“this car” $\rightarrow$ “the car”); 950 of 1,163 commands qualify by tag. The separate verified analysis in Table 12 uses 648 rewrites. Under the preregistered rule 1,049 qualify, with unchanged conclusions. (iii) Runs were interrupted once and resumed to raise concurrency; resumed runs skip completed examples, and calls in flight at interruption were discarded and rerun, so each example is recorded once. (iv) On RefCOCOg the API returned errors for one or two Gemini requests per condition even after retries; those expressions are excluded pairwise (n=397–399). (v) The preregistered RefCOCOg runs reused the driving-scene prompt; after review we reran RefCOCOg with a neutral prompt and new first answers (\S{}8); these reruns, like the calibration, threshold, re-encoding, replication-batch, identity, contrastive, and verified-language analyses, are post hoc and exploratory. \textbf{Costs.} All new experiments together cost under \$150 in API charges.

\section{Data and Licenses}

Talk2Car commands are distributed with nuScenes images (CC BY-NC-SA 4.0); RefCOCOg expressions are distributed over COCO images (annotations CC BY 4.0; images under Flickr terms). We use them for non-commercial research evaluation only, collect no new data, and do not redistribute dataset images beyond the examples shown here.

\begin{thebibliography}{51}
\bibitem[Akula(2020)]{ref1}
Akula, A.; Gella, S.; Al-Onaizan, Y.; Zhu, S.-C.; and Reddy, S. 2020. Words Aren’t Enough, Their Order Matters: On the Robustness of Grounding Visual Referring Expressions. In \emph{Proceedings of the 58th Annual Meeting of the Association for Computational Linguistics}, 6555–6565.

\bibitem[Anthropic(2026)]{ref2}
Anthropic. 2026. System Card: Claude Sonnet 5. \url{https://www.anthropic.com/claude-sonnet-5-system-card}.

\bibitem[Bai(2025)]{ref3}
Bai, S.; Cai, Y.; Chen, K.; Chen, K.; Chen, Z.; Chen, Z.; et al. 2025. Qwen3-VL Technical Report. \emph{arXiv preprint arXiv:2511.21631}.

\bibitem[Caesar(2020)]{ref4}
Caesar, H.; Bankiti, V.; Lang, A. H.; Vora, S.; Liong, V. E.; Xu, Q.; Krishnan, A.; Pan, Y.; Baldan, G.; and Beijbom, O. 2020. nuScenes: A Multimodal Dataset for Autonomous Driving. In \emph{Proceedings of the IEEE/CVF Conference on Computer Vision and Pattern Recognition (CVPR)}.

\bibitem[Card(2020)]{ref5}
Card, D.; Henderson, P.; Khandelwal, U.; Jia, R.; Mahowald, K.; and Jurafsky, D. 2020. With Little Power Comes Great Responsibility. In \emph{Proceedings of the 2020 Conference on Empirical Methods in Natural Language Processing (EMNLP)}, 9263–9274.

\bibitem[Chang(2025a)]{ref6}
Chang, A.; Huang, L.; Bhatia, P.; Kass-Hout, T.; Ma, F.; and Xiao, C. 2025a. MedHEval: Benchmarking Hallucinations and Mitigation Strategies in Medical Large Vision-Language Models. \emph{arXiv preprint arXiv:2503.02157}.

\bibitem[Chang(2026)]{ref7}
Chang, A.; Huang, L.; Boyd, A. J.; Bhatia, P.; Kass-Hout, T.; Ma, F.; and Xiao, C. 2026. MedSIGHT: Towards Grounded Visual Comprehension in Medical Large Vision-Language Models. \emph{arXiv preprint arXiv:2606.06760}.

\bibitem[Chang(2025b)]{ref8}
Chang, A.; Huang, L.; Boyd, A. J.; Bhatia, P.; Kass-Hout, T.; Xiao, C.; and Ma, F. 2025b. Focus on What Matters: Enhancing Medical Vision-Language Models with Automatic Attention Alignment Tuning. In Che, W.; Nabende, J.; Shutova, E.; and Pilehvar, M. T., eds., \emph{Proceedings of the 63rd Annual Meeting of the Association for Computational Linguistics (Volume 1: Long Papers)}, 9357–9372. Vienna, Austria: Association for Computational Linguistics. ISBN 979-8-89176-251-0.

\bibitem[Chen(2026)]{ref9}
Chen, B.; Liu, X.; Ao, Y.; and Qiu, J. 2026. Revisiting Greedy Decoding for Visual Question Answering: A Calibration Perspective. In Lee, H.-Y.; Dev, S.; Li, J. J.; and Elliott, D., eds., \emph{Proceedings of the 2026 Conference on Empirical Methods in Natural Language Processing}, 14954–14973. Budapest, Hungary: Association for Computational Linguistics. ISBN 979-8-89176-459-0.

\bibitem[Chen(2026)]{ref10}
Chen, B.; Liu, X.; and Qiu, J. 2026. Mask What Matters: Mitigating Object Hallucinations in Multimodal Large Language Models with Object-Aligned Visual Contrastive Decoding. In Baez Santamaria, S.; Somayajula, S. A.; and Yamaguchi, A., eds., \emph{Proceedings of the 19th Conference of the European Chapter of the Association for Computational Linguistics (Volume 4: Student Research Workshop)}, 9–16. Rabat, Morocco: Association for Computational Linguistics. ISBN 979-8-89176-383-8.

\bibitem[Chen(2027)]{ref11}
Chen, J.; Zhang, M.; Shi, S.; Zhang, H.; Sun, X.; and Zhang, X. 2027. Questions as Codes: Correcting Multimodal Reasoning at Test Time. In \emph{Proceedings of the AAAI Conference on Artificial Intelligence}. Accepted, to appear.

\bibitem[Cirik(2018)]{ref12}
Cirik, V.; Morency, L.-P.; and Berg-Kirkpatrick, T. 2018. Visual Referring Expression Recognition: What Do Systems Actually Learn? In \emph{Proceedings of the 2018 Conference of the North American Chapter of the Association for Computational Linguistics: Human Language Technologies, Volume 2 (Short Papers)}, 781–787.

\bibitem[Deruyttere(2019)]{ref13}
Deruyttere, T.; Vandenhende, S.; Grujicic, D.; Van Gool, L.; and Moens, M.-F. 2019. Talk2Car: Taking Control of Your Self-Driving Car. In \emph{Proceedings of the 2019 Conference on Empirical Methods in Natural Language Processing (EMNLP)}, 2088–2098.

\bibitem[Dror(2018)]{ref14}
Dror, R.; Baumer, G.; Shlomov, S.; and Reichart, R. 2018. The Hitchhiker’s Guide to Testing Statistical Significance in Natural Language Processing. In \emph{Proceedings of the 56th Annual Meeting of the Association for Computational Linguistics (Volume 1: Long Papers)}, 1383–1392.

\bibitem[Google DeepMind(2026)]{ref15}
Google DeepMind. 2026. Gemini 3 Flash Model Card. \url{https://deepmind.google/models/model-cards/gemini-3-flash/}.

\bibitem[Gou(2024)]{ref16}
Gou, Z.; Shao, Z.; Gong, Y.; Shen, Y.; Yang, Y.; Duan, N.; and Chen, W. 2024. CRITIC: Large Language Models Can Self-Correct with Tool-Interactive Critiquing. In \emph{The Twelfth International Conference on Learning Representations}.

\bibitem[Huang(2024)]{ref17}
Huang, J.; Chen, X.; Mishra, S.; Zheng, H. S.; Yu, A. W.; Song, X.; and Zhou, D. 2024. Large Language Models Cannot Self-Correct Reasoning Yet. In \emph{International Conference on Learning Representations (ICLR)}.

\bibitem[Kamath(2023)]{ref18}
Kamath, A.; Hessel, J.; and Chang, K.-W. 2023. What’s “up” with Vision-Language Models? Investigating Their Struggle with Spatial Reasoning. In \emph{Proceedings of the 2023 Conference on Empirical Methods in Natural Language Processing}, 9161–9175.

\bibitem[Kamoi(2024)]{ref19}
Kamoi, R.; Zhang, Y.; Zhang, N.; Han, J.; and Zhang, R. 2024. When Can LLMs Actually Correct Their Own Mistakes? A Critical Survey of Self-Correction of LLMs. \emph{Transactions of the Association for Computational Linguistics}, 12: 1417–1440.

\bibitem[Kazemzadeh(2014)]{ref20}
Kazemzadeh, S.; Ordonez, V.; Matten, M.; and Berg, T. 2014. ReferItGame: Referring to Objects in Photographs of Natural Scenes. In \emph{Proceedings of the 2014 Conference on Empirical Methods in Natural Language Processing (EMNLP)}.

\bibitem[Kim(2023)]{ref21}
Kim, G.; Baldi, P.; and McAleer, S. 2023. Language Models Can Solve Computer Tasks. In \emph{Advances in Neural Information Processing Systems (NeurIPS)}.

\bibitem[Lakens(2017)]{ref22}
Lakens, D. 2017. Equivalence Tests: A Practical Primer for t Tests, Correlations, and Meta-Analyses. \emph{Social Psychological and Personality Science}, 8(4): 355–362.

\bibitem[Lee(2024)]{ref23}
Lee, S.; Park, S. H.; Jo, Y.; and Seo, M. 2024. Volcano: Mitigating Multimodal Hallucination through Self-Feedback Guided Revision. In \emph{Proceedings of the 2024 Conference of the North American Chapter of the Association for Computational Linguistics: Human Language Technologies (Volume 1: Long Papers)}, 391–404.

\bibitem[Li(2025)]{ref24}
Li, J.; Du, G.; Li, J.; Goh, S. K.; Wang, W.; Wang, Y.; Liu, F.; Tang, H.-K.; Alharbi, S.; He, D.; and Zhang, M. 2025. Multi-Modality Expansion and Retention for LLMs through Parameter Merging and Decoupling. In Che, W.; Nabende, J.; Shutova, E.; and Pilehvar, M. T., eds., \emph{Proceedings of the 63rd Annual Meeting of the Association for Computational Linguistics (Volume 1: Long Papers)}, 30866–30887. Vienna, Austria: Association for Computational Linguistics. ISBN 979-8-89176-251-0.

\bibitem[Li(2026a)]{ref25}
Li, X.; Lian, L.; Yang, Y.; Xia, Y.; Liu, C. C.; Xu, Y.; Ma, Y.; Cao, J.; and Gong, Y. 2026a. UNMATCH: Selective Unbalanced Token-Patch Matching for Forensic Image-Claim Verification. \emph{arXiv preprint arXiv:2609.31766}.

\bibitem[Li(2026b)]{ref26}
Li, X.; Xia, Y.; Zhao, X.; Xu, Y.; Liu, Y.; Lu, C.; Long, Y.; Ma, Y.; Cao, J.; Fan, L.; and Xu, Y. 2026b. GRACE: Grounded Reasoning via Adapter Composition and Evidence-Aware Calibration for Educational Visual Question Answering. \emph{arXiv preprint arXiv:2608.19355}.

\bibitem[Liao(2025)]{ref27}
Liao, Y.-H.; Mahmood, R.; Fidler, S.; and Acuna, D. 2025. Can Large Vision-Language Models Correct Semantic Grounding Errors By Themselves? In \emph{Proceedings of the IEEE/CVF Conference on Computer Vision and Pattern Recognition (CVPR)}.

\bibitem[Madaan(2023)]{ref28}
Madaan, A.; Tandon, N.; Gupta, P.; Hallinan, S.; Gao, L.; Wiegreffe, S.; Alon, U.; Dziri, N.; Prabhumoye, S.; Yang, Y.; et al. 2023. Self-Refine: Iterative Refinement with Self-Feedback. In \emph{Advances in Neural Information Processing Systems (NeurIPS)}.

\bibitem[Mao(2016)]{ref29}
Mao, J.; Huang, J.; Toshev, A.; Camburu, O.; Yuille, A. L.; and Murphy, K. 2016. Generation and Comprehension of Unambiguous Object Descriptions. In \emph{Proceedings of the IEEE Conference on Computer Vision and Pattern Recognition (CVPR)}.

\bibitem[Nasiriany(2024)]{ref30}
Nasiriany, S.; Xia, F.; Yu, W.; Xiao, T.; Liang, J.; Dasgupta, I.; Xie, A.; Driess, D.; Wahid, A.; Xu, Z.; et al. 2024. PIVOT: Iterative Visual Prompting Elicits Actionable Knowledge for VLMs. In \emph{Proceedings of the 41st International Conference on Machine Learning (ICML)}.

\bibitem[OpenAI(2025)]{ref31}
OpenAI. 2025. GPT-5.1 Instant and GPT-5.1 Thinking System Card Addendum. \url{https://openai.com/index/gpt-5-system-card-addendum-gpt-5-1/}.

\bibitem[Pan(2024)]{ref32}
Pan, L.; Saxon, M.; Xu, W.; Nathani, D.; Wang, X.; and Wang, W. Y. 2024. Automatically Correcting Large Language Models: Surveying the Landscape of Diverse Automated Correction Strategies. \emph{Transactions of the Association for Computational Linguistics}, 12: 484–506.

\bibitem[Ravi(2024)]{ref33}
Ravi, N.; Gabeur, V.; Hu, Y.-T.; Hu, R.; Ryali, C.; Ma, T.; Khedr, H.; Rädle, R.; Rolland, C.; Gustafson, L.; et al. 2024. SAM 2: Segment Anything in Images and Videos. \emph{arXiv preprint arXiv:2408.00714}.

\bibitem[Ren(2026)]{ref34}
Ren, H.; Fan, L.; Pao, H.; Guo, H.; Zia, Z.; Chen, Y.; Schwing, A.; and Hua, G. 2026. Beyond the Timeline: Augmenting Long-Video Memory with Grounded Entity Biographies. arXiv:2609.38155.

\bibitem[Sclar(2024)]{ref35}
Sclar, M.; Choi, Y.; Tsvetkov, Y.; and Suhr, A. 2024. Quantifying Language Models’ Sensitivity to Spurious Features in Prompt Design or: How I Learned to Start Worrying about Prompt Formatting. In \emph{The Twelfth International Conference on Learning Representations}.

\bibitem[Shinn(2023)]{ref36}
Shinn, N.; Cassano, F.; Gopinath, A.; Narasimhan, K.; and Yao, S. 2023. Reflexion: Language Agents with Verbal Reinforcement Learning. In \emph{Advances in Neural Information Processing Systems (NeurIPS)}.

\bibitem[Shtedritski(2023)]{ref37}
Shtedritski, A.; Rupprecht, C.; and Vedaldi, A. 2023. What Does CLIP Know About a Red Circle? Visual Prompt Engineering for VLMs. In \emph{Proceedings of the IEEE/CVF International Conference on Computer Vision (ICCV)}.

\bibitem[Stechly(2023)]{ref38}
Stechly, K.; Marquez, M.; and Kambhampati, S. 2023. GPT-4 Doesn’t Know It’s Wrong: An Analysis of Iterative Prompting for Reasoning Problems. \emph{arXiv preprint arXiv:2310.12397}.

\bibitem[Tripathy(2026)]{ref39}
Tripathy, A.; and Krishnan, A. 2026. Iterative Visual Thinking and the Self-Correction Mirage in VLM Grounding. \emph{arXiv preprint arXiv:2606.13156}.

\bibitem[Tyen(2024)]{ref40}
Tyen, G.; Mansoor, H.; Cărbune, V.; Chen, P.; and Mak, T. 2024. LLMs Cannot Find Reasoning Errors, but Can Correct Them Given the Error Location. In \emph{Findings of the Association for Computational Linguistics: ACL 2024}.

\bibitem[Valmeekam(2023)]{ref41}
Valmeekam, K.; Marquez, M.; and Kambhampati, S. 2023. Can Large Language Models Really Improve by Self-critiquing Their Own Plans? \emph{arXiv preprint arXiv:2310.08118}.

\bibitem[Xiong(2026)]{ref42}
Xiong, S.; Payani, A.; Gungordu, O.; and Fekri, F. 2026. DIVE: Unlocking Self-Improvement in Frozen Language Models Through Diversity-Driven Skill Evolution. \emph{arXiv preprint arXiv:2608.12486}.

\bibitem[Xu(2026)]{ref43}
Xu, C.; Su, B.; Chen, Z.; Xu, R.; Dai, S.; and Qiu, X. 2026. Same-Number Citation Swaps: Stress-Testing Jev as a Financial Evidence Judge. \emph{arXiv preprint arXiv:2610.08675}.

\bibitem[Yang(2023)]{ref44}
Yang, J.; Zhang, H.; Li, F.; Zou, X.; Li, C.; and Gao, J. 2023. Set-of-Mark Prompting Unleashes Extraordinary Visual Grounding in GPT-4V. \emph{arXiv preprint arXiv:2310.11441}.

\bibitem[Yao(2026)]{ref45}
Yao, K.; Hu, C.; Chen, J.; Giahi, R.; Maragheh, R. Y.; Morishetti, L.; Hong, Z.; Su, Y.; Xu, J.; Korpeoglu, E.; and Achan, K. 2026. An Explicit Feedback Contract for Iterative ML-Agent Harnesses. \emph{arXiv preprint arXiv:2610.28798}.

\bibitem[Ye(2026)]{ref46}
Ye, W.; Zhou, Y.; Yao, J.; and Ge, J. 2026. What Does a Repair Agent Gain from Remembering Its Failure? An Exploratory Study on Real Python Bugs. \emph{arXiv preprint arXiv:2610.41433}.

\bibitem[Yu(2016)]{ref47}
Yu, L.; Poirson, P.; Yang, S.; Berg, A. C.; and Berg, T. L. 2016. Modeling Context in Referring Expressions. In \emph{European Conference on Computer Vision (ECCV)}.

\bibitem[Zeng(2026)]{ref48}
Zeng, H.; and Luo, X. 2026. Does reflective LLM feedback survive a wet-lab-scale label budget? \emph{arXiv preprint arXiv:2611.01908}.

\bibitem[Zhou(2026a)]{ref49}
Zhou, Y.; Choi, L. Y.; Wen, J.; Ye, W.; and Yao, J. 2026a. How Much Can Repeated Running Buy? A Measured Variance Ceiling for LLM Code Evaluation. \emph{arXiv preprint arXiv:2606.00920}.

\bibitem[Zhou(2026b)]{ref50}
Zhou, Y.; Yao, J.; Liu, Y.; Dong, Z.; Ye, W.; Wen, J.; and Choi, L. Y. 2026b. Single Canonical Prompts Underestimate LLM Safety’s Surface-Form Sensitivity. \emph{arXiv preprint arXiv:2608.02665}.

\bibitem[Zhou(2026c)]{ref51}
Zhou, Y.; Ye, W.; Liu, Y.; Dong, Z.; Yao, J.; and Ge, J. 2026c. Style Over Substance: Content-Invariant Wrappers Flip LLM Safety-Judge Verdicts. \emph{arXiv preprint arXiv:2609.08236}.
\end{thebibliography}
\end{document}